\documentclass[11pt]{article}

\usepackage[preprint]{acl}

\usepackage{times}
\usepackage{latexsym}
\usepackage[T1]{fontenc}
\usepackage[utf8]{inputenc}
\usepackage{microtype}
\usepackage{inconsolata}

\usepackage{graphicx}
\usepackage{booktabs}
\usepackage{tabularx}
\usepackage{multirow}
\usepackage{amsmath}
\usepackage{amssymb}

\graphicspath{{./}}

\title{GraphRAG Without a Graph Database: \\
Dual-Index Triplet Retrieval on a Standard Search Engine}

\author{Yeongji Noh \quad Mintae Kim \quad Youngsub Han \quad Byoung-Ki Jeon\thanks{Work done while at LG Uplus.} \quad Sangyeob Lee\footnotemark[1] \\
LG Uplus, Seoul, South Korea \\
\texttt{\{yeongji66,iammt,yshan042\}@lguplus.co.kr}}

\begin{document}
\maketitle

\begin{abstract}
Production RAG teams that already operate a text-search engine are reluctant to add a graph database just to get GraphRAG-style gains. We ask whether LLM-extracted $(S,R,O)$ \textbf{triplets can instead be stored as a second index in the same standard text-search engine} and retrieved by the same hybrid pipeline (BM25 + dense + reranker) used for text, with no graph store or traversal algorithm. In an \textbf{offline feasibility study} on a fixed snapshot of a real 26K-document Korean customer-support corpus (not deployed to live traffic), the deciding variable is the \emph{delivery form}: inlining the identical verbalized triplets into document bodies lowers retrieval \emph{below} the text-only baseline, while indexing them separately raises recall@10 by \textbf{+9.1pp} on a 762-query gold set. Under the token-matched control the second index gains on \textbf{four of five corpora and loses on ESCI} ($-$0.69pp); we do not yet know what determines the size of the gain. On the industrial corpus, answer accuracy rises \textbf{+4.6pp on average over four GPT-5.1 runs} (+2.4 to +7.1pp, every run positive), at +0.3--0.9\% retrieval latency; six open-weights runs average +3.9pp (sign test $p{=}0.13$), so the direction is consistent but the size is uncertain. On MultiHop-RAG, against HippoRAG2 \textbf{with the same answer LLM and the same reranker}, the dual index leads end-to-end by +1.82pp and +4.83pp with two answer LLMs; on HotpotQA there is no end-to-end gain, as retrieval is already near-saturated.
\end{abstract}

\section{Introduction}
\label{sec:intro}

\subsection{Background}

Retrieval-augmented generation \citep[RAG;][]{lewis2020rag} grounds LLM outputs in an external corpus, typically indexed as text chunks searched with BM25, dense embeddings, or a hybrid \citep{karpukhin2020dpr,lin2021pyserini}. This text-only formulation has two known weaknesses: chunk-level matching is brittle for multi-hop questions with scattered evidence, and information density varies with heterogeneous chunk lengths.

GraphRAG-style methods address these gaps by extracting \emph{(subject, relation, object)} triplets with an LLM and using them as a complementary representation. Published systems deliver those triplets to the generator in one of two ways. \emph{Graph-traversal} systems build an entity graph and walk it---community detection in Microsoft GraphRAG~\citep{edge2024graphrag}, personalized PageRank in HippoRAG~\citep{gutierrez2024hipporag}---at the cost of a dedicated graph store or a non-standard retrieval algorithm. \emph{Flatten-and-retrieve} systems avoid the graph by verbalizing structured knowledge into text---inlined into the corpus (KELM~\citep{agarwal2021kelm}), indexed as retrieval units in a single unified pool (UniK-QA~\citep{oguz2022unikqa}, UDT-QA~\citep{ma2022udtqa}), or prepended directly to the prompt (KAPING~\citep{baek2023kaping}).

We take the flatten-and-retrieve route---the KG-to-text step is established prior work, and we do not claim it---but show that \textbf{where the verbalized facts live decides whether they help}. Across two corpora (our industrial corpus and public MultiHop-RAG), folding the identical verbalized triplets into document bodies or pooling them in the \emph{same} index moves retrieval by only $-$6.8 to $+$0.8pp around the text-only baseline; the same triplets as a \emph{second} index of the same engine (same hybrid pipeline, per-index quotas, document-id union) lift it by \textbf{+9.1pp} and \textbf{+9.6pp} (\S\ref{sec:analysis}). Run head-to-head against a graph-traversal state of the art (HippoRAG2) in our setup (same corpus, answer LLM, and reranker), it wins on two of three retrieval benchmarks and on MultiHop-RAG end-to-end accuracy under both generators we test (\S\ref{sec:multihop}).

Terminology: throughout (including the title), ``GraphRAG'' refers to the \emph{knowledge source}---LLM-extracted triplets---not to graph-traversal retrieval; we claim no benefit from traversing graph structure.

\subsection{Research question}

This paper asks: \emph{Can we integrate LLM-extracted triplets into a RAG pipeline without introducing a separate graph database, using only the text-search engine that production systems already operate? If so, which delivery form of the triplets pays off; what does it gain over a text-only baseline and over graph-traversal GraphRAG under matched conditions; and across which corpora does the gain hold under matched cost controls?}

\subsection{Contributions}

\begin{enumerate}
\item \textbf{Operational design without a graph store.} We propose a dual-index retrieval architecture in which LLM-extracted $(S, R, O)$ triplets are stored as flat documents in a \emph{second} index of the same standard text-search engine cluster and searched with the same hybrid (BM25 + dense + reranker) pipeline used for the text index. No graph database, no traversal algorithm, no second query API---the deployment cost is one additional index plus a one-time extraction pass (quantified in Limitations).
\item \textbf{Industrial-corpus evaluation.} On a 26K-document Korean customer-support corpus from the knowledge base behind an AI assistant that customer-support agents use (evaluated offline on a fixed snapshot, not live traffic), the dual index lifts retrieval coverage@10 by \textbf{+8.5pp} ($n{=}200$; coverage@1 \textbf{+28.0pp}) and answer accuracy by \textbf{+4.6pp} on average (four GPT-5.1 runs, $n{=}170$, $+$2.4 to $+$7.1pp, all positive), at \textbf{+0.3--0.9\%} latency ($+$4--16~ms).
\item \textbf{Delivery form, not verbalization, is the deciding variable, characterized with cost controls.} Beyond the flatten-and-retrieve literature, we isolate \emph{where} verbalized triplets should live: on the industrial corpus, inlining (60.4) and unified pooling (55.5) drop retrieval below the text-only baseline (62.3 recall@10) while separate indexing lifts it to 71.4---$+$3.5pp of which requires the extracted triplets, not mere sentence granularity---and the single-index-vs-second-index gap replicates on MultiHop-RAG; under an iso-token cost control the second index pays off on four of five corpora and loses on one (ESCI, $-$0.69pp; \S\ref{sec:analysis}); we do not yet know what predicts the size of the gain.
\item \textbf{Cross-dataset results and a same-generator comparison with graph-traversal SOTA.} On the public benchmarks the gains are mixed in size: MultiHop-RAG official accuracy \textbf{+2.17pp} (Qwen3.5-27B) / \textbf{+6.47pp} (Llama-3.1-8B), HotpotQA Supporting-Paragraph All-Hit \textbf{+2.9pp} (no end-to-end gain), and a token-matched loss on ESCI. Against the official HippoRAG2 run in our setup with the same answer LLM and reranker, the dual index leads end-to-end on MultiHop-RAG by \textbf{+1.82pp} (Qwen3.5) / \textbf{+4.83pp} (Llama), and at retrieval by \textbf{+11.34pp} (industrial) / \textbf{+9.35pp} (MultiHop-RAG) with one loss ($-$1.17pp, HotpotQA; \S\ref{sec:multihop}).
\end{enumerate}

\section{Related Work}
\label{sec:related}

\paragraph{RAG and hybrid retrieval.} Combining lexical (BM25) and dense retrieval~\citep{karpukhin2020dpr,lin2021pyserini} with a cross-encoder reranker~\citep{nogueira2019passage} is the production standard for RAG~\citep{lewis2020rag}. Our triplet index reuses this same pipeline---the contribution is the \emph{second index}, not a new retrieval algorithm.

\paragraph{Graph-based RAG and its infrastructure cost.} Graph-traversal GraphRAG systems need dedicated graph infrastructure (community detection in Microsoft GraphRAG~\citep{edge2024graphrag}, personalized PageRank in HippoRAG/HippoRAG2~\citep{gutierrez2024hipporag,gutierrez2025hipporag2}, Neo4j behind LangChain GraphRetriever). We remove this assumption: the triplet graph is queried as a second text-search index. For extraction we use a closed 26-relation taxonomy on the industrial corpus (following~\citet{trajanoska2023llmkg}) and open extraction~\citep{stanovsky2018oie} with light alias normalization on the public benchmarks.

\paragraph{Flatten-and-retrieve: verbalized structured knowledge as retrieval units.} The four closest systems differ in \emph{where the verbalized facts live} and \emph{how they reach the generator}: KELM~\citep{agarwal2021kelm} folds synthetic sentences from KG triples into the retrieval corpus itself; UniK-QA~\citep{oguz2022unikqa} and UDT-QA~\citep{ma2022udtqa} index them in a \emph{single unified pool} with one ranking; KAPING~\citep{baek2023kaping} retrieves triples directly and prepends them to the prompt, with no document index. None of the four isolates the effect of delivery form under identical triplets; \S\ref{sec:analysis} measures all three forms on our corpus---corpus-level inlining, a UniK-QA-style unified pool, and a second index with its own candidate quota---with a cost-matched control.

\section{Proposed System}
\label{sec:method}

\subsection{Overall architecture}

\begin{figure}[!t]
\centering
\includegraphics[width=0.84\columnwidth]{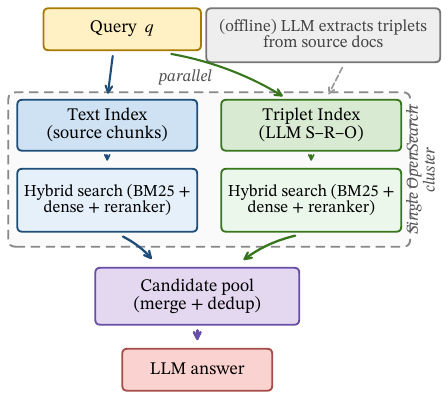}
\caption{Dual-index retrieval: both indexes co-locate in one text-search-engine cluster and are queried by the same hybrid retriever; no separate graph database.}
\label{fig:arch}
\end{figure}

The system has two halves: an \textbf{offline extraction pipeline} and an \textbf{online retrieval+generation pipeline} (Figure~\ref{fig:arch}). A query is dispatched in parallel to two indexes co-located in the same standard text-search-engine cluster (e.g., OpenSearch or Elasticsearch)---a text index over source chunks and a triplet index over LLM-extracted S--R--O records verbalized into short surface strings, built offline from the same source documents.

\subsection{Triplet extraction pipeline}

\begin{figure}[!t]
\centering
\includegraphics[width=0.84\columnwidth]{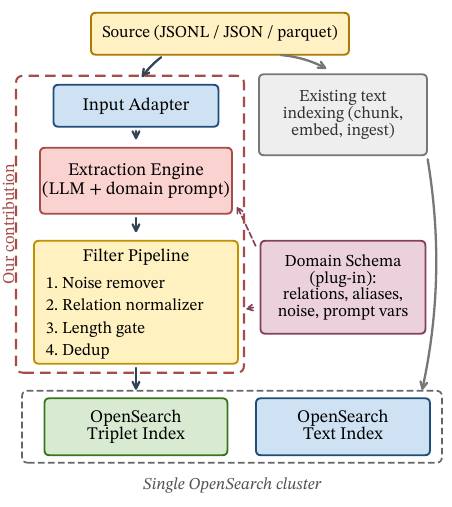}
\caption{Triplet extraction pipeline. Dashed box marks our contribution; text indexing is unchanged. Domain-specific behavior is encapsulated in a \texttt{DomainSchema} plug-in with four hooks (allowed relations, aliases, noise filters, prompt variables): the industrial corpus uses a 26-relation closed taxonomy across 7 categories; the public benchmarks use open relations with light alias normalization.}
\label{fig:extraction}
\end{figure}

Figure~\ref{fig:extraction} shows the extraction pipeline: an \textbf{Input Adapter} (normalizes JSONL/JSON/parquet), an \textbf{Extraction Engine} (LLM call with domain-conditioned prompt, JSON triplet parse), and a \textbf{Filter Pipeline} (drops noise relations, normalizes aliases, enforces length bounds, deduplicates). Filtered triplets are \textbf{verbalized into short surface strings}---a fluent Korean sentence template on the industrial corpus, a ``$\langle S \rangle$ $\langle R \rangle$ $\langle O \rangle$'' concatenation on the English benchmarks---which become the searchable body of each triplet document, with $(S, R, O)$, $\text{src\_id}$, $\text{pos}$ as metadata. \textbf{The hybrid retriever thus operates on verbalized triplet sentences with no graph-specific operator}, identical to the text-chunk path.

\subsection{Dual-index retrieval}

At query time the query is dispatched \emph{in parallel} to both indexes; each runs the same hybrid retrieval (BM25 + dense + cross-encoder reranker); the candidate sets are deduplicated and unioned into $\mathcal{C} = \mathcal{C}_{\text{text}} \cup \mathcal{C}_{\text{graph}}$ and passed to the answer LLM. Both indexes co-locate in one cluster (no new infrastructure), the retrieval mechanism is identical (no duplicated operations or observability), and the parallel searches add minimal latency. Because triplet documents average 49 tokens versus $\approx$2{,}356 for industrial text chunks, we allow \emph{asymmetric pool sizes} between the indexes (e.g., text=10$+$graph=30; Appendix~\ref{app:ablations}).

\section{Experimental Setup}
\label{sec:setup}

\subsection{Datasets}

We evaluate on three datasets that vary in language and domain:
(i) \textbf{Industrial corpus} (Korean customer-support, 26{,}044 documents): the knowledge base behind an AI assistant that customer-support agents use to look up answers (product, plan and add-on-service descriptions, business rules, required-document guides, troubleshooting guides; 14{,}119 content documents, 11{,}401 required-document guides, 524 file-type entries). We re-indexed a fixed snapshot in our research environment and evaluated entirely offline (never connected to live traffic; the assistant runs its own separate stack); text chunks average about 2{,}356 tokens. Evaluation uses two query sets: 200 internal test cases, each pairing a question with gold documents and a reference answer, serve retrieval coverage and, on the 170 whose reference answers passed manual validation, answer accuracy; 762 questions written by the assistant's operations team carry gold documents only and serve the delivery-form, control and HippoRAG2 comparisons (Appendix~\ref{app:aicc-coverage});
(ii) \textbf{MultiHop-RAG}~\citep{tang2024multihoprag}, English multi-hop QA over news, val split with 2{,}255 questions (after filtering 301 null-query items); and
(iii) \textbf{HotpotQA}~\citep{yang2018hotpotqa}, English multi-hop QA, dev (distractor) split sampled to 1{,}500 questions and 14{,}593 paragraphs.
Two further public corpora, WixQA~\citep{cohen2025wixqa} and ESCI~\citep{reddy2022esci}, appear only in the cost-matched control (\S\ref{sec:analysis}). A chart-QA experiment (ChartQA~\citep{masry2022chartqa}) is reported in Appendix~\ref{app:chartqa} and is not part of the paper's claims.

\subsection{Retriever configuration}

The industrial corpus uses a hybrid pipeline (BM25 + dense + cross-encoder reranker) on a standard text-search engine; the public benchmarks reproduce the same architecture with open-source models (\texttt{rank-bm25} + BGE-M3 + BGE-reranker-v2-m3; RRF fusion $k{=}60$, pools of 30, final $k_{\text{text}}{=}10$, $k_{\text{graph}}{=}20$). TF-IDF ablations (Appendix~\ref{app:tfidf}) show the dual-index gain is preserved across retriever strengths.

\subsection{Baselines and metrics}

We compare four configurations:
\textbf{C0} (no-context): LLM answers from parametric memory only;
\textbf{C\textsubscript{text}}: text-index only, the standard RAG baseline;
\textbf{C1}: triplet-index only, a GraphRAG-style ablation;
\textbf{C\textsubscript{dual}}: our proposed dual-index configuration ($\mathcal{C}_{\text{text}} \cup \mathcal{C}_{\text{graph}}$, deduplicated).
Retrieval is reported as answer-pool coverage@$K$ (industrial, $n{=}200$), Evidence Hit Rate (MultiHop-RAG), or Supporting-Paragraph F1 (HotpotQA); industrial delivery-form and HippoRAG2 comparisons report recall@10 on a separate 762-query gold set (\S\ref{sec:analysis}). Answer quality follows the official scoring for each dataset: domain accuracy (industrial), official word-intersection accuracy~\citep{tang2024multihoprag} for MultiHop-RAG, and Exact Match and F1~\citep{yang2018hotpotqa} for HotpotQA. Latency is reported as \% overhead over C\textsubscript{text}.

\section{Results}
\label{sec:results}

Table~\ref{tab:summary} gives, for each dataset, the metric, $n$, answer model, and text-only and second-index numbers at the retrieval and answer levels; later sections refer back to it. On the industrial corpus, the 200 test cases serve coverage and (170 validated) answer accuracy, and the 762 operations-team questions serve the delivery-form, control and HippoRAG2 comparisons (\S\ref{sec:setup}).

\begin{table*}[t]
\centering
\small
\setlength{\tabcolsep}{5pt}
\begin{tabular}{llllccc}
\toprule
\textbf{Dataset} & \textbf{Metric ($n$)} & \textbf{Answer model} & \textbf{Level} & \textbf{Text-only} & \textbf{$+$ 2nd index} & \textbf{$\Delta$ (pp)} \\
\midrule
Industrial & coverage@10 (200) & --- & retrieval & 56.0 & 64.5 & $+$8.5 \\
 & recall@10 (762) & --- & retrieval & 62.3 & 71.4 & $+$9.1 \\
 & accuracy (170), 4-run mean & GPT-5.1 & answer & 70.6 & 75.1 & $+$4.6 \\
 & accuracy (170), 6-run mean & Qwen3.6-27B & answer & 54.6 & 58.5 & $+$3.9 \\
\midrule
MultiHop-RAG & Evidence Hit (2{,}255) & --- & retrieval & 78.2 & 87.8 & $+$9.6 \\
 & official Acc (2{,}255) & Qwen3.5-27B & answer & 72.82 & 74.99 & $+$2.17 \\
 & official Acc (2{,}255) & Llama-3.1-8B & answer & 48.78 & 55.25 & $+$6.47 \\
\midrule
HotpotQA & SP All-Hit (1{,}500) & --- & retrieval & 86.6 & 89.5 & $+$2.9 \\
 & EM (1{,}500) & Qwen3.5-27B & answer & 58.9 & 58.3 & $-$0.67 \\
\bottomrule
\end{tabular}
\caption{Summary by dataset. C0 (no retrieval) on MultiHop-RAG: 77.4 (Qwen3.5-27B), 30.7 (Llama-3.1-8B); both Qwen arms sit below it. $\Delta$ uses unrounded values; the HotpotQA EM difference is not significant.}
\label{tab:summary}
\end{table*}

\subsection{Industrial corpus}
\label{sec:industrial}

On the industrial Korean corpus ($n{=}200$ for retrieval; $n{=}170$ for answer), we measure the dual index at two layers. At the \textbf{retrieval layer}, holding Text at top-10 and adding Graph triplets, \emph{answer-pool coverage@K} (the pool contains the gold document or a triplet attributed to it) rises monotonically with no degradation on any query: coverage@1 19.5\% $\rightarrow$ \textbf{47.5\%} ($+$28.0pp) and coverage@10 56.0\% $\rightarrow$ \textbf{64.5\%} ($+$8.5pp) at Text-10$+$Graph-30 (Table~\ref{tab:coverage-main}; the graph-pool sweep is in Appendix~\ref{app:aicc-coverage})---Graph retrieval surfaces gold documents that text reranking misses. At the \textbf{answer layer}, accuracy improves by \textbf{+4.6pp} on average over four paired GPT-5.1 runs (sd 1.9, $+$2.4 to $+$7.1pp, every run positive) on the $n{=}170$ cases whose reference answers passed manual validation (fixed retrieval Text-10 vs.\ Text-10$+$Graph-30). The first run gave $+$7.1pp (70.0\% $\rightarrow$ 77.1\%; 23 gained vs.\ 11 lost, exact McNemar $p{=}0.058$), the other three $+$4.7/$+$4.1/$+$2.4pp; an iso-token text arm (top-11) averages 72.2\% vs.\ 75.1\% for C\textsubscript{dual}; a larger token budget explains about a third of the gain. Six open-weights runs (Qwen3.6-27B) on the same 170 queries give $+$1.2 to $+$6.5pp (mean $+$3.9pp, per-query sign test 44:30, $p{=}0.13$; Limitations): the retrieval-layer gain appears answer-model-independent in the two generators we tried, its conversion generator-dependent. Per-query latency increases by \textbf{+0.3--0.9\%} ($+$4--16 ms). Triplet-only (C1) is consistently worse than C\textsubscript{text} here and under Qwen3.5-27B in \S\ref{sec:multihop}.

\begin{table}[t]
\centering
\small
\setlength{\tabcolsep}{4pt}
\begin{tabular}{lcccc}
\toprule
\textbf{Config} & \textbf{@1} & \textbf{@3} & \textbf{@5} & \textbf{@10} \\
\midrule
Text-10 (text-only) & 19.5 & 38.0 & 46.5 & 56.0 \\
Text-10$+$Graph-30 & \textbf{47.5} & \textbf{55.0} & \textbf{59.5} & \textbf{64.5} \\
\midrule
$\Delta$ & $+$28.0 & $+$17.0 & $+$13.0 & $+$8.5 \\
\bottomrule
\end{tabular}
\caption{Answer-pool coverage@$K$ (\%) on the industrial corpus ($n{=}200$).}
\label{tab:coverage-main}
\end{table}

\subsection{MultiHop-RAG}
\label{sec:multihop}

\begin{table}[t]
\centering
\small
\setlength{\tabcolsep}{3pt}
\begin{tabular}{lcccc}
\toprule
\textbf{Baseline} & \textbf{EM} & \textbf{F1} & \textbf{Acc} & \textbf{Ev.\ Hit} \\
\midrule
C0 (no-context)        & 75.9 & 77.0 & \textbf{77.4} & -- \\
C\textsubscript{text}  & 71.7 & 72.5 & 72.8 & 78.2 \\
C1 (triplet only)      & 64.8 & 65.7 & 66.0 & 73.1 \\
\textbf{C\textsubscript{dual}} & \textbf{73.8} & \textbf{74.7} & \textbf{75.0} & \textbf{87.8} \\
\bottomrule
\end{tabular}
\caption{MultiHop-RAG val (2{,}255 questions, Qwen3.5-27B-FP8), hybrid retriever. ``Acc'' is the official word-intersection accuracy~\citep{tang2024multihoprag}; ``Ev.\ Hit'' is URL-match against the gold evidence list. CIs in Appendix~\ref{app:bootstrap}; TF-IDF ablation in Appendix~\ref{app:tfidf}.}
\label{tab:multihop-main}
\end{table}

\paragraph{Qwen3.5-27B answers many questions without retrieval.} No-context (C0, 77.4\% Acc) beats every retrieval baseline (Table~\ref{tab:multihop-main}): MultiHop-RAG gold answers are dominated by well-known entities memorized by Qwen3.5-27B---the ``model-known fact'' failure mode~\citep{mallen2023parametric}. Both the text-only and the dual arm sit below C0, so the paired $+$2.17pp (95\% CI $[+1.06, +3.24]$) is a significant difference between the two arms, not evidence that retrieval helps this generator. We therefore rely on the retrieval-side diagnostic and a replication with a weaker-memorizing generator. \textbf{Evidence Hit Rate} shows dual over text-only by \textbf{+9.6pp} (78.2 $\rightarrow$ 87.8\%) under the hybrid retriever and \textbf{+10.3pp} under TF-IDF (Appendix~\ref{app:tfidf}); per question type the dual EM gain concentrates on \emph{comparison} queries ($+$4.9pp; inference $+$1.0pp; temporal $-$0.5pp, CI including zero), with every type positive under the Llama replication (Appendix~\ref{app:graphrag-comparison}).

\paragraph{Replication with Llama-3.1-8B.} Re-running C\textsubscript{text}/C1/C\textsubscript{dual} with \textbf{Llama-3.1-8B-Instruct} (the answer LLM of \citet{han2025graphragsurvey}), retrieval fixed: C0 is 30.7\% Acc (vs.\ 77.4\% with Qwen3.5-27B), so far less of each answer is available without retrieval. Official accuracy ($n{=}2{,}255$): C\textsubscript{text} 48.78\%, C1 50.38\%, C\textsubscript{dual} \textbf{55.25\%}---a dual$-$text gain of \textbf{+6.47pp}, in the same direction as, and larger than, the $+$2.17pp with Qwen3.5-27B. Within their own setup, \citet{han2025graphragsurvey}'s KG-GraphRAG triplet+text variant falls \emph{below} their text-only RAG (48.51 vs.\ 67.02); we refrain from absolute cross-setup comparison (Appendix~\ref{app:graphrag-comparison}).

\paragraph{Same-generator comparison with HippoRAG2.} We treat cross-system answer-accuracy comparisons as valid \emph{only within a single generator}, so we ran the official HippoRAG2~\citep{gutierrez2025hipporag2} directly in our setup---same corpus scope, chunking, answer prompt, official scoring, and answer LLM (MultiHop-RAG val, $n{=}2{,}255$, paired). With Qwen3.5-27B: HippoRAG2 72.28 as shipped, 73.17 given the same cross-encoder reranker as our arms, vs.\ C\textsubscript{dual} \textbf{74.99}---\textbf{+1.82pp} over reranker-matched (95\% CI $[+0.58, +3.02]$, exact McNemar $p{=}0.003$), $+$2.71pp over as-shipped. Under the Llama-3.1-8B replication the margin widens: 50.33 / 50.42 vs.\ \textbf{55.25} (\textbf{+4.83pp} over reranker-matched, $+$4.92pp over as-shipped; CI $[+3.19, +6.56]$, $p{<}0.001$). Our text-only arm is level with reranker-matched HippoRAG2 under Qwen3.5 ($-$0.35pp, $p{=}0.42$) and slightly below it under Llama ($-$1.64pp, CI $[-2.84, -0.35]$, $p{=}0.011$): the graph signal helps HippoRAG2 there, and the dual index adds more. HippoRAG2's OpenIE and query-time LLM calls ran on Qwen3.5-27B, the same model as our extractor. The retrieval stage agrees: paired deltas vs.\ reranker-matched HippoRAG2 are $+$11.34pp on the industrial corpus (recall@10, $n{=}741$; CI $[+8.10, +14.57]$; paired-$n$ accounting in Appendix~\ref{app:aicc-coverage}), $+$9.35pp on MultiHop-RAG (evidence-hit@10; $[+8.56, +10.17]$), and $-$1.17pp on HotpotQA ($n{=}1{,}500$; $[-1.90, -0.43]$, $p{<}0.01$)---two wins and one loss. Full blocks in Table~\ref{tab:graphrag-detail}.

\subsection{HotpotQA}
\label{sec:hotpotqa}

HotpotQA (dev distractor, 1{,}500 sampled questions, 14{,}593 paragraphs) exhibits only weak parametric leakage (C0 EM $25.9\%$), so retrieval differences propagate to answer accuracy unmasked. (see Appendix~\ref{app:hotpot-main}).

Three observations:
(1)~retriever strength dominates answer accuracy (TF-IDF $\rightarrow$ hybrid lifts C\textsubscript{text} EM by $+$12pp);
(2)~dual~$\approx$~text on answer accuracy (within $\pm 0.7$pp EM) even though the retrieval-stage gain is clear (SP All-Hit---every supporting paragraph retrieved---86.6\% $\rightarrow$ 89.5\%, $+$2.9pp under Hybrid)---the MultiHop-RAG attenuation pattern, here without the leakage confound;
(3)~the gain concentrates in comparison queries ($n{=}286$: \textbf{+1.4pp EM}, 71.7 vs.\ 70.3; bridge $n{=}1{,}214$: mildly negative)---triplets help precisely where the question juxtaposes two entity attributes.

\section{Analysis and Discussion}
\label{sec:analysis}

\paragraph{The gain is consistent in direction, not in size.}
Across the three datasets, text$\rightarrow$dual is positive in direction: $+$4.6pp mean answer accuracy (industrial, four GPT-5.1 runs), $+$9.6pp evidence hit (MultiHop-RAG), and positive-to-neutral on HotpotQA. The size varies by corpus and generator, and the token-matched control adds a loss on ESCI. C1 trails C\textsubscript{text} under TF-IDF wherever we measured it (independently reproduced by \citet{han2025graphragsurvey}); where C1 reaches parity or edges ahead---the Llama replication---C\textsubscript{dual} still beats both: the triplet index is a \emph{complement}, not a replacement.

\paragraph{Delivery form, not triplet content, decides whether the knowledge helps.}
\looseness=-1
Could one avoid the second index by folding triplet text into each chunk, or pooling triplets in the \emph{same} index (a UniK-QA-style unified pool)? We measured both with identical triplets and retrieval. Inlining lowers recall@10 below the text-only baseline (60.4 vs.\ 62.3); the unified pool falls further, to \textbf{55.5} ($-$6.82pp, CI $[-10.2, -3.4]$): short triplet documents crowd the ranking (7.4 distinct docs per top-10). Collapsing to the top-10 \emph{distinct} documents recovers it to 59.8---level with text-only (CI $[-5.9, +0.8]$) yet 11.5pp under the dual union. The same triplets as a second index with their own quota raise the dual union to \textbf{71.4} ($+$9.1pp). A sentence-granularity control isolates what requires extraction: a second index of raw sentences lifts text-only to 67.8; the triplet index adds \textbf{+3.54pp} beyond it ($[+1.4, +5.8]$, $p{=}0.002$; Appendix~\ref{app:isotoken})---granularity buys $\sim$3/5 of the gain, extraction the rest. On public MultiHop-RAG ($n{=}2{,}255$) every single-index form lands within $-$5.1 to $+$0.8pp of text-only while the dual index beats the best by \textbf{+8.9pp} ($[+8.1, +9.7]$; Appendix~\ref{app:isotoken}). Delivery form, not triplet content, decides: neither KELM-style inlining nor UniK-QA-style pooling realizes the gain; the second index with its own quota does (\S\ref{sec:related}).

\paragraph{Is the gain the knowledge, or just a bigger pool? A cost-matched control.}
\looseness=-1
Because C\textsubscript{dual}'s union retrieves more documents than a true top-10, its gain could merely reward a larger context window. We gave C\textsubscript{text} the chunk count whose token budget is nearest C\textsubscript{dual}'s ($\pm$5\%; paired bootstrap), adding the control-only WixQA and ESCI corpora (\S\ref{sec:setup}). Retrieval deltas: MultiHop-RAG \textbf{+9.25pp}, industrial \textbf{+7.35pp}, WixQA \textbf{+4.83/+4.25pp}, HotpotQA \textbf{+1.90pp}---all significant---and ESCI \textbf{$-$0.69pp}, the one loss (per-corpus $n$ and CIs in Appendix~\ref{app:isotoken}). A document-count match (which hands C\textsubscript{text} 1.06--2.28$\times$ the token budget) keeps three of the four gains, with WixQA and ESCI within noise; the gain is not a pool-size artifact.

One hypothesis for the ESCI loss: with 11.5 gold documents per query (vs.\ 1.3 industrial), an eleventh text chunk may help as often as the triplet channel. We have not tested this, and MultiHop-RAG (2.62 gold documents per query) has the largest token-matched gain, so gold density alone does not predict it.

\paragraph{Query-conditioned routing.} The dual index is not uniformly beneficial: it helps most on \emph{comparison} queries ($+$4.9pp EM), and short single-entity queries can be distracted by orthogonal triplets (Table~\ref{tab:multihop-qtype}). A lightweight router ($<$1\,ms) sends such queries to text-only, raising in-sample industrial accuracy from 77.1\% to 78.2\% (Appendix~\ref{app:routing}).

\section{Conclusion}
\label{sec:conclusion}

\looseness=-1
A second index in a standard text-search engine can deliver retrieval gains without a graph database: on four of five corpora under a token-matched control, with one loss (ESCI), and ahead of reranker-matched HippoRAG2 end-to-end on MultiHop-RAG (\S\ref{sec:results}). On the industrial corpus the answer gain is positive in all ten paired runs, but its size is uncertain. Where the triplets live decides their worth---no single-index form approaches the separate second index on either corpus (\S\ref{sec:analysis})---and offline, the marginal cost is one index, one extraction pass, and $+$0.3--0.9\% latency.

\section*{Limitations}

\paragraph{Deployment status: released components, undeployed system.} Nothing reported in this paper runs in production, as the abstract states. The AI assistant whose knowledge base forms the industrial corpus runs on its own separate stack, which we do not describe; the triplet-extraction pipeline and the dual index built on it are research systems, evaluated offline on a fixed corpus snapshot against operator-supplied test cases, with adoption still under review. The in-house embedding model and cross-encoder reranker have a different status, which we state explicitly: they are \emph{released production models}, in company-wide use in other internal search systems, but they are not the components serving this corpus, which runs on that service's own infrastructure. The retrieval stack compared here is a research instance we operate, not part of any service. We therefore claim no production experience for the retrieval designs compared in this paper: what the industrial results establish is an offline, within-system comparison on a real corpus, not a track record under live traffic.

\paragraph{Single extraction model and offline-pipeline scaling.} The triplets for the industrial corpus, MultiHop-RAG and HotpotQA are produced by a single open-weights LLM (Qwen3.5-27B-Instruct, FP8 via vLLM) served tensor-parallel across two NVIDIA GeForce RTX~5090 GPUs (32\,GB each); the control-only WixQA and ESCI corpora were extracted with Qwen3.6-27B (on 994 industrial documents the two versions differ by $-$0.2 triplets per document, not significant). On that rig the 26K-document industrial corpus took $\approx$6\,h of wall-clock time with 15 parallel workers---12 GPU-hours, or 1.7 GPU-seconds per document---plus $\approx$30\,min to index the resulting triplets. The 609-article MultiHop-RAG corpus took ${\approx}45$\,min on the same rig; its articles are longer, so the per-document cost is higher while the per-character rate stays comparable. Incremental ingestion costs 7--10\,s per document served one at a time (5--8\,s extraction, ${<}0.5$\,s per triplet to embed in batch, ${<}1$\,s to index), so a 100-document increment completes in $\approx$1.5\,min at the parallelism above or $\approx$15\,min served serially. The public corpora share one open relation-extraction prompt with no per-corpus tuning; only the industrial corpus uses a domain-specific extraction prompt, and a traversal-based route faces the same domain-adaptation choice at its own extraction step, so that engineering cost is not specific to this design. For high-velocity ingest scenarios where this offline cost is the bottleneck (e.g., hundreds of new documents per day), the natural mitigation is to swap in a smaller extractor (7B/14B distilled or specialized) and re-validate the dual-index gain. We treat the 27B extractor as a \emph{single point on the cost--quality surface} rather than a settled choice; extractor size sensitivity, alternative model families (Llama-3.1, Mistral, GPT-4-class), and the cost--quality trade-off curve are explicit future work.

\paragraph{Index lifecycle and synchronization with mutable source corpora.} Both indexes store \texttt{src\_id} on every record, so single-document updates can in principle propagate to the triplet index via the same upstream change-data-capture pipeline that maintains the text index (re-extract triplets for the affected \texttt{src\_id}, delete-then-bulk-insert). We did not, however, exercise this lifecycle end-to-end under production change rates (the industrial evaluation uses a fixed corpus snapshot), so concerns such as stale-triplet windows, partial-update consistency, and re-extraction-cost amortization are not characterized in this paper. We mark this as the most important deployment-readiness item for follow-up work.

\paragraph{Heterogeneous answer models across datasets.} The answer-generation model differs by dataset: GPT-5.1 on the industrial corpus (the strongest closed-weights model available when these experiments were run; open-weights replications are reported below), and Qwen3.5-27B on MultiHop-RAG and HotpotQA (the appendix ChartQA experiment uses Qwen2.5-VL-7B). This heterogeneity reflects the answer models available for each setting and the Llama-3.1-8B replication originally chosen for comparability with \citet{han2025graphragsurvey}. Crucially, we never compare absolute accuracy \emph{across} models or datasets; every claim is a \emph{within-dataset, within-model} text$\rightarrow$dual gain. Where we evaluate the same dataset with two answer models (MultiHop-RAG: Qwen3.5-27B and Llama-3.1-8B), the sign and direction of the dual$-$text gain agree, indicating the direction is not specific to one model. The \emph{magnitude}, however, is model-dependent: on the industrial corpus, the retrieval-layer improvement (coverage@10 $+$8.5pp; \S\ref{sec:industrial}) is independent of the answer model, but the degree to which it converts into answer accuracy scales with the model's ability to integrate atomic triplet context---GPT-5.1 realizes $+$7.1pp in the original run (23 gained / 11 lost, exact McNemar $p{=}0.058$; three later paired replications give $+$4.7/$+$4.1/$+$2.4pp, four-run mean $+$4.6pp with sd 1.9---the original run sits at the top of the run distribution, and we report the mean alongside it wherever the headline appears) whereas six open-weights runs with Qwen3.6-27B on the same 170 queries realize a smaller $+$3.9pp on average ($+$1.2/$+$2.4/$+$5.3/$+$6.5/$+$1.8/$+$6.5pp; the first run: C\textsubscript{text} 52.9\% $\rightarrow$ C\textsubscript{dual} 54.1\%, 16 gained / 14 lost, exact McNemar $p{=}0.86$; sign test over all six, $p{=}0.13$). Qwen3.6-27B is a newer release, distinct from the Qwen3.5-27B used on MultiHop-RAG and HotpotQA; we chose it as the open-weights release current when this replication was run. The effect is therefore model-capability-dependent. We read this as: the dual index reliably improves what the LLM \emph{can see}, while how much of that converts to a correct answer depends on the answer model's context-integration capacity.

\paragraph{Parametric memorization in MultiHop-RAG.} Our \S\ref{sec:multihop} analysis already documents the most consequential limitation of the public-benchmark evaluation: on MultiHop-RAG val, no-context (C0$=$75.9\% EM / 77.4\% Acc) beats every retrieval baseline because gold answers concentrate on well-known entities (FTX, OpenAI, Trump) that Qwen3.5-27B memorizes from pre-training. This is the ``model-known fact'' failure mode of RAG~\citep{mallen2023parametric} and is a property of the \emph{benchmark}, not of our system. We mitigate by reporting per-question-type sub-populations (Table~\ref{tab:multihop-qtype}) and by cross-checking against \citet{han2025graphragsurvey} on Llama~3.1-8B/70B. Our Llama~3.1-8B replication provides a particularly clean check: C0 is only 30.7\% Acc (vs.\ 77.4\% Acc for Qwen3.5-27B), so far less of each answer is recalled without retrieval, and the dual-over-text gain there is larger (+6.47pp vs.\ +2.17pp under Qwen3.5-27B). This replicates the direction of the Qwen result; it does not show that retrieval helps the Qwen generator, whose text and dual arms both sit below C0. The generator-independent evidence is at retrieval (evidence hit $+$9.6pp). A residual concern is the \emph{index} itself: the extractor (Qwen3.5-27B) memorizes MultiHop-RAG answers, so extracted triplets could in principle import parametric knowledge absent from the source documents. A source-grounding audit of 300 uniformly sampled triplets per corpus (GPT-4.1 judge, temperature 0) finds 91.3\% of MultiHop-RAG triplets and 95.7\% of industrial triplets fully or partially grounded in their source document (8.7\% and 4.3\% unsupported, respectively); even if every unsupported triplet were parametric leakage, index contamination is ${\leq}8.7$\%. HotpotQA (\S\ref{sec:hotpotqa}), which has substantially weaker leakage (C0 EM $25.9\%$), provides a further complementary check.

\paragraph{Closed-taxonomy curation cost.} The 26 canonical relations for the industrial corpus were drafted by an LLM prompted with author-supplied domain context and worked examples, then curated by the authors over a few review passes; no dedicated domain expert was involved, and the total effort was on the order of hours rather than days. This cost is small at our corpus size (26K documents) but does not amortize across heterogeneous domains: a deployment that spans, say, customer support \emph{and} finance \emph{and} clinical notes would in principle require a separate taxonomy per domain or a unified taxonomy whose design cost grows non-linearly. We did not compare against automatic taxonomy-induction methods (OpenIE, OntoGPT, schema-LLM prompting), so we cannot quantify when the curation cost stops being worthwhile.

\paragraph{Scope: multi-hop QA, not global summarization.} All benchmarks in this paper are question answering over retrievable evidence. Workloads that motivate community-summarization GraphRAG---global ``what are the main themes'' queries over a whole corpus---are untested here, and we do not claim the dual index covers them; the title's claim is scoped to the retrieval-augmented QA setting we evaluate. Separately, the $n{=}170$ answer-evaluation subset excludes 30 of the 200 queries whose \emph{reference answers} failed manual validation; the criterion is a property of the reference answers alone, not of any system output.

\paragraph{Evaluation-set size and statistical significance.} For MultiHop-RAG ($n{=}2{,}255$) and HotpotQA ($n{=}1{,}500$) we report 95\% percentile bootstrap CIs (1{,}000 resamples, seed 42) in Appendix~\ref{app:bootstrap}. On HotpotQA, the overall dual$-$text gap ($-$0.67pp EM) is not significant, consistent with the near-parity result discussed in \S\ref{sec:hotpotqa}. For the industrial corpus, retrieval is deterministic and the answer LLM runs greedy (temperature $0$), so point estimates are reported alongside exact McNemar statistics, which are computable from the paired outcomes without re-running the system ($+$7.1pp: 23 gained / 11 lost, $p{=}0.058$; open-weights $+$1.2pp: 16 gained / 14 lost, $p{=}0.86$; both on the $n{=}170$ queries whose reference answers passed manual validation). Because concurrent batching in the serving engine makes even temperature-0 decoding effectively stochastic across runs, we additionally replicated the open-weights arm five more times on the same 170 queries\footnote{Of the five additional runs, the first ($+$2.4pp) was served without speculative decoding and the other four with it (MTP, 2 draft tokens); a fixed prompt produced identical greedy output under both configurations, and we treat serving-configuration drift as part of the run-to-run variance being measured.}: the dual$-$text gain is positive in all six runs ($+$1.2/$+$2.4/$+$5.3/$+$6.5/$+$1.8/$+$6.5pp; mean $+$3.9, sd $2.4$; C\textsubscript{text} $54.6{\pm}1.7\%$, C\textsubscript{dual} $58.5{\pm}2.5\%$), while a per-query sign test on the six-run mean outcomes does not reach significance (44 queries favor dual, 30 favor text, $p{=}0.13$). The direction is replication-robust; the magnitude is not established---consistent with the model-capability-dependent reading above.

\paragraph{Reranker disclosure and latency.} On the industrial corpus we use a hybrid retrieval pipeline (standard text-search engine + BM25 + dense + an in-house cross-encoder reranker that is not publicly released). On the public benchmarks (MultiHop-RAG, HotpotQA) we use the open-source BGE-reranker-v2-m3, which is fully disclosed and reproducible. Latency numbers ($+$0.3--0.9\%, $+$4--16~ms) are measured on the industrial pipeline under parallel dispatch to the two indexes; they do not characterize the sequential fallback that would apply if the search-engine cluster were under capacity pressure, nor do they apply to the BGE-reranker open-source setup, which has its own latency profile depending on hardware.

\paragraph{Triplet retrieval and substring-based metrics.} HotpotQA's official Supporting-Paragraph F1 and MultiHop-RAG's official retrieval metrics (Hits@K/MAP@K/MRR@K) rely on substring matching against gold spans or paragraph titles. Although our triplets are verbalized into short surface strings, each covers only one $(S, R, O)$ atom and rarely contains the multi-token spans these metrics require. Under these official metrics, \emph{any} triplet-only retrieval scores 0\%, regardless of its actual contribution; consequently a dual-index that pools text and triplet candidates reduces to its text component. We therefore report the impact of the triplet index through two complementary signals: (i) the \textbf{answer accuracy} under each baseline (C\textsubscript{text} vs.\ C\textsubscript{dual}; if dual triplets bring useful evidence, the LLM's answer accuracy reflects this), and (ii) our internal \textbf{title-level Supporting-Paragraph Hit / All-Hit} at retrieval (the same SP-* metric used in \S\ref{sec:hotpotqa} and the Abstract, paragraph-granularity, evaluable for both text and triplet retrieval). The mismatch between atomic-fact retrieval and substring-based evidence metrics is a metric-definition limitation rather than a failure of triplet retrieval; a metric that scores triplet retrieval directly (e.g., embedding-based gold-evidence overlap or LLM-judge evidence containment) is left to future work.

\paragraph{Asymmetric pool sizing ablation in appendix.} The text$=$20 / graph$=$20 / top-5 ablation that motivates our asymmetric-pool design is reported in Appendix~\ref{app:ablations} rather than the main body. Readers who care about the optimal $(|\mathcal{C}_{\text{text}}|, |\mathcal{C}_{\text{graph}}|)$ trade-off should consult that table; the main-body numbers use a single configuration per dataset.

\section*{Ethical Considerations}

\paragraph{Data ethics.} The industrial corpus is the knowledge base of an AI assistant that customer-support agents use: 26{,}044 guide documents on products, rate plans and add-on services, business rules, required documents and troubleshooting procedures, written by the operating company for its agents. These documents describe services and procedures rather than individual customers, and the corpus contains no conversation logs. The 200-query evaluation set (questions, reference answers and gold documents) and the 762-query retrieval set are internal test cases supplied by the team that operates the service. The corpus and both query sets are proprietary and are not released; we report aggregate results only. The public benchmarks---MultiHop-RAG~\citep{tang2024multihoprag}, HotpotQA~\citep{yang2018hotpotqa}, ChartQA~\citep{masry2022chartqa}, and the control-only WixQA~\citep{cohen2025wixqa} and ESCI~\citep{reddy2022esci}---are used under their original licenses and intended uses. No re-identification was attempted on any dataset.

\paragraph{Hallucination and deployment risk.} Like all RAG systems, ours can return answers that look fluent but are wrong, either because the retrieved context is incomplete, because the LLM ignores correct context, or because the extracted triplets contain extraction errors. In a customer-support setting, an incorrect answer about a tariff, eligibility, or refund policy can cause real harm to the end user. The dual-index system described here was evaluated \emph{offline} on a fixed corpus snapshot and was \emph{not} deployed to live customers as part of this study. We recommend that any production adoption layer at least (i) a calibrated abstention threshold, (ii) periodic audit sampling, and (iii) a documented escalation path before exposing answers to end users.

\paragraph{Energy and environmental footprint.} Triplet extraction is the dominant compute cost in our pipeline and is a \emph{one-time, offline} expense. Extracting triplets for the industrial corpus (26{,}044 documents) with Qwen3.5-27B on two NVIDIA GeForce RTX~5090 GPUs (FP8 via vLLM, tensor-parallel~2) took ${\approx}6$\,h of wall-clock time (12 GPU-hours); the 609-article MultiHop-RAG corpus took ${\approx}45$\,min on the same rig. Online retrieval and generation add no GPU cost beyond the answer LLM (the text-search engine runs CPU-only), and the second index does not require an additional graph-database process. Compared with personalized-PageRank-based GraphRAG systems that must keep a graph store online and run iterative traversal per query, our design has a \emph{lower} steady-state energy footprint at inference time. We did not measure carbon emissions directly; the relevant numbers should be derived from the operator's data-center power-mix disclosure.

\paragraph{Use of generative AI.} We used Anthropic's Claude models, mainly through the Claude Code tool, throughout this work: (i)~\emph{experiments}---writing and modifying the extraction, retrieval, evaluation and analysis code, and running experiments; (ii)~\emph{analysis}---computing statistics, checking results for errors, and drafting interpretations; and (iii)~\emph{writing}---drafting, translating and revising the text, tables and figures. An LLM also drafted candidate relations for the industrial extraction schema from author-supplied domain instructions and examples (\S\ref{sec:method}); the authors selected the final 26 relations. The reported measurements were obtained by executing code on the datasets described above, not written by a language model. The LLMs used as system components or judges (triplet extraction, answer generation, and the grounding audit) are named where they are used. The authors directed the work, reviewed its outputs, and take full responsibility for the content.

\bibliography{refs}

\appendix

\section{Industrial-corpus coverage by graph pool size and extended gold-set accounting}
\label{app:aicc-coverage}

Table~\ref{tab:aicc-coverage} reports answer-pool coverage@$K$ on the industrial corpus ($n{=}200$) as the graph pool size $N$ grows, holding the text pool fixed at top-10. Coverage@$K$ is the fraction of queries whose gold document---or a triplet attributed to it---is present in the pool Text top-$K$ $+$ Graph $N$ (the @$K$ column varies the text depth). Adding graph triplets is monotone---no query loses coverage---because the dual pool is a superset of the text-only pool. The effect is largest at small $K$ (coverage@1 $+$28.0pp at $N{=}30$), indicating that graph retrieval surfaces gold documents missed by text reranking rather than merely re-ordering them. Each graph triplet adds $\approx$49 tokens versus $\approx$2{,}356 tokens for a text chunk, so the added triplet text for $N{=}30$ is only $\approx$6\% of a ten-chunk context; the measured per-query LLM input grows from $\sim$23K to $\sim$25K tokens (Table~\ref{tab:pool-ablation}), roughly 9\% from rounded counts.

\begin{table}[h]
\centering
\small
\setlength{\tabcolsep}{4pt}
\begin{tabular}{lcccc}
\toprule
\textbf{Config} & \textbf{@1} & \textbf{@3} & \textbf{@5} & \textbf{@10} \\
\midrule
Text-10 (baseline) & 19.5 & 38.0 & 46.5 & 56.0 \\
\;\;$+$Graph-5   & 34.0 & 45.5 & 53.0 & 60.0 \\
\;\;$+$Graph-10  & 42.0 & 51.5 & 57.0 & 62.0 \\
\;\;$+$Graph-15  & 45.5 & 54.0 & 58.5 & 63.5 \\
\;\;\textbf{$+$Graph-30} & \textbf{47.5} & \textbf{55.0} & \textbf{59.5} & \textbf{64.5} \\
\midrule
$\Delta$ (G30$-$base) & $+$28.0 & $+$17.0 & $+$13.0 & $+$8.5 \\
\bottomrule
\end{tabular}
\caption{Answer-pool coverage@$K$ (\%) on the industrial corpus ($n{=}200$), Text-10 fixed, graph pool $N$ varied.}
\label{tab:aicc-coverage}
\end{table}

\paragraph{Extended industrial gold set: paired-$n$ accounting.} Beyond the 200-query internal evaluation set above, the matched-condition comparisons on the industrial corpus use a 762-query gold set independently authored by the assistant's operations team on the same corpus snapshot. Paired evaluations against HippoRAG2 on this set use $n{=}741$: $762 - 3$ (queries whose gold documents were created after the corpus snapshot and are therefore absent from it) $- 18$ (rows belonging to 7 duplicated question texts, deduplicated); the delivery-form, collapsing, and sentence-granularity comparisons use the full $n{=}762$. The HippoRAG2 arm on this corpus runs with the same dense encoder as our arms and, in the reranker-matched configuration reported in \S\ref{sec:multihop}, the same cross-encoder reranker, so the comparison is not handicapped by weaker Korean text encoders on the HippoRAG2 side. Its OpenIE/NER extraction and query-time calls run on the same Qwen3.5-27B (FP8 via vLLM) that extracts our triplets, each system with its own extraction prompt (HippoRAG2 as shipped); we did not separate the effect of the model from that of the prompt. HippoRAG2's released parser (v2.0.0a4) reads LLM output with Python \texttt{eval()}, which silently drops a chunk when the response contains JSON literals such as \texttt{true}; the maintainers later replaced it with JSON parsing. We recover such chunks on the industrial corpus (72 of 16{,}126; 0.6\% of triplets). The correction does not drive the result: with and without it, any-hit@10 after reranking is identical on all 748 paired queries (60.7), and the Dual$-$HippoRAG2 margin is $+$11.34pp in both cases. An earlier, unpublished version of this comparison ran HippoRAG2 on the newer Qwen3.6-27B; re-indexing with Qwen3.5-27B moved the retrieval deltas by at most 0.4pp (industrial $+$11.47 to $+$11.34, MultiHop-RAG $+$9.16 to $+$9.35, HotpotQA $-$0.80 to $-$1.17) and the answer-level margins from $+$2.00 to $+$1.82pp (Qwen3.5) and $+$5.85 to $+$4.83pp (Llama).

\paragraph{Gold documents per query.} The gold-density figures quoted in \S\ref{sec:analysis} are means over the evaluation queries: 11.52 on ESCI ($n{=}441$), 2.62 on MultiHop-RAG, and on the industrial corpus 1.26 for the 762-query set and 2.19 for the 200-query set.

\paragraph{Unified-pool arm detail.} The unified-pool ablation of \S\ref{sec:analysis} indexes the 26{,}044 original chunks and 325{,}409 verbalized triplet documents together in one index per channel; each triplet document inherits its source document's identifiers, so recall matching follows the same document-attribution rule as the dual union. Retrieval is identical to the text arm (hybrid BM25 + dense + cross-encoder reranker, top-30 units, channel filter). Results on the 762-query gold set: recall@10 55.5 (unified) vs.\ 62.3 (text-only) vs.\ 71.4 (dual), paired deltas $-$6.82pp (95\% CI $[-10.24, -3.41]$) vs.\ text-only and $-$15.88pp ($[-18.90, -12.99]$) vs.\ dual, 10{,}000-resample bootstrap. The top-10 units contain on average 7.36 distinct documents; at 20 units the unified pool reaches 63.0 vs.\ 67.8 for text-only. Collapsing duplicate-document units (the field-collapsing configuration a practitioner might use) and keeping the top-10 \emph{distinct} documents recovers the unified pool to 59.8: the deficit against text-only shrinks to $-$2.49pp and loses significance (95\% CI $[-5.91, +0.79]$), while the deficit against the dual union remains at $-$11.5pp. Under no configuration does the unified pool realize the dual gain.

\section{Query-conditioned routing on the industrial corpus}
\label{app:routing}

Queries in the industrial corpus carry two metadata labels assigned by the AI assistant: a \textbf{channel} ($\in\{$HOME, MOBILE$\}$) and a \textbf{question type} (\texttt{qtype} $\in\{$search, recommendation, $\dots\}$). We construct a lightweight router that, given $(\text{channel}, \text{qtype})$, deterministically dispatches the query either to the text-only baseline or to the dual index. The routing decision is a precomputed lookup (sub-millisecond) and is fully transparent to the downstream answer LLM.

\paragraph{Routing policy.} The routing target per segment is the argmax of \{text-only, dual\} answer accuracy on the $n{=}170$ evaluation set itself; the reported 78.2\% is therefore an \emph{in-sample deployment simulation} of deterministic metadata routing, not a held-out learned router. (The per-query oracle upper bound on the same set is 85.3\%.) The resulting policy is intuitive: HOME$\times$search queries---typically short, single-entity lookups already well-served by text retrieval---route to text-only; all other segments route to the dual index (Table~\ref{tab:routing-segments}).

\paragraph{Per-segment accuracy ($n{=}170$, GPT-5.1).}

\begin{table}[ht]
\centering
\small
\setlength{\tabcolsep}{4pt}
\begin{tabular}{lcccc}
\toprule
\textbf{Segment} & $n$ & \textbf{Text} & \textbf{Dual} & \textbf{Chosen} \\
\midrule
HOME $\times$ search       &  11 & \textbf{90.9} & 72.7 & text \\
HOME $\times$ recommendation & 74 & 85.1 & \textbf{93.2} & dual \\
MOBILE $\times$ search       & 27 & 40.7 & \textbf{55.6} & dual \\
MOBILE $\times$ recommendation & 58 & 60.3 & \textbf{67.2} & dual \\
\midrule
Weighted average            & 170 & 70.0 & 77.1 & \textbf{78.2} \\
\bottomrule
\end{tabular}
\caption{Routing policy and per-segment answer accuracy (\%, $n{=}170$ answer-validated queries, GPT-5.1). The router lifts weighted accuracy from 77.1\% (uniform dual) to \textbf{78.2\%} in-sample and saves graph-index calls on the HOME$\times$search segment (6.5\% of queries).}
\label{tab:routing-segments}
\end{table}

\paragraph{Why routing helps.} The dual index hurts on HOME$\times$search because graph triplets surface lexically related but topically orthogonal documents that distract a strong answer LLM on already-easy queries. On the other three segments, where queries are longer or require multi-hop entity composition, the dual index gains in our measurements. Routing is therefore not a sophisticated learned policy but a \emph{deployment-aware default}: don't pay the dual-index cost on queries that don't need it.

\section{GraphRAG comparison detail}
\label{app:graphrag-comparison}

Table~\ref{tab:graphrag-detail} reports same-generator accuracy comparisons on the MultiHop-RAG val split: every block holds the answer LLM fixed, and the HippoRAG2 rows are the official system run directly in our setup (same corpus scope, chunking, answer prompt, and official scoring), not numbers quoted from other pipelines.

\begin{table}[h]
\centering
\small
\setlength{\tabcolsep}{3pt}
\begin{tabularx}{\columnwidth}{Xlc}
\toprule
\textbf{Method} & \textbf{LLM} & \textbf{Acc.} \\
\midrule
\multicolumn{3}{l}{\textit{Same generator: Qwen3.5-27B --- hybrid retriever}} \\
\addlinespace[2pt]
HippoRAG2 (in our setup, as shipped) & Qwen3.5-27B & 72.28 \\
HippoRAG2 ($+$ same reranker)        & Qwen3.5-27B & 73.17 \\
Ours (C\textsubscript{text})         & Qwen3.5-27B & 72.82 \\
Ours (C1, triplets only)             & Qwen3.5-27B & 66.03 \\
\textbf{Ours (C\textsubscript{dual})} & Qwen3.5-27B & \textbf{74.99} \\
\midrule
\multicolumn{3}{l}{\textit{Same generator: Llama~3.1-8B --- hybrid retriever}} \\
\addlinespace[2pt]
HippoRAG2 (in our setup, as shipped) & Llama~3.1-8B & 50.33 \\
HippoRAG2 ($+$ same reranker)        & Llama~3.1-8B & 50.42 \\
Ours (C\textsubscript{text})         & Llama~3.1-8B & 48.78 \\
Ours (C1, triplets only)             & Llama~3.1-8B & 50.38 \\
\textbf{Ours (C\textsubscript{dual})} & Llama~3.1-8B & \textbf{55.25} \\
\midrule
\multicolumn{3}{l}{\textit{Same generator: Qwen3.5-27B --- TF-IDF retriever}} \\
\addlinespace[2pt]
Ours (C\textsubscript{text}) & Qwen3.5-27B & 71.26 \\
Ours (C1, triplets only)     & Qwen3.5-27B & 61.72 \\
\textbf{Ours (C\textsubscript{dual})} & Qwen3.5-27B & \textbf{72.59} \\
\bottomrule
\end{tabularx}
\caption{MultiHop-RAG val official word-intersection accuracy (\%), same-generator comparisons only ($n{=}2{,}255$, paired). HippoRAG2 rows are the official system executed in our setup (same corpus scope, chunking, answer prompt, official scoring; OpenIE/NER and query-time calls on Qwen3.5-27B, the same model as our extractor), with and without the cross-encoder reranker used by our arms. Answer-accuracy comparisons across \emph{different} answer LLMs are not valid and are not shown; earlier drafts quoted \citet{han2025graphragsurvey}'s Llama-based numbers here, which we now cite only for within-their-setup observations (\S\ref{sec:multihop}). Paired dual-index margins: Qwen3.5-27B $+$1.82pp over reranker-matched HippoRAG2 (95\% CI $[+0.58, +3.02]$, exact McNemar $p{=}0.003$); Llama~3.1-8B $+$4.83pp (95\% CI $[+3.19, +6.56]$, $p{<}0.001$).}
\label{tab:graphrag-detail}
\end{table}

\paragraph{Per-question-type breakdown (Qwen3.5-27B).} Table~\ref{tab:multihop-qtype} reports our per-question-type EM. Inference queries are saturated by parametric memory (C0 82.5\%; dual gains $+$13.2pp over C0 but only $+$1.0pp over text). Comparison queries show the largest dual$-$text margin ($+$4.9pp), consistent with structured triplets helping when entity attributes must be juxtaposed.

\begin{table}[h]
\centering
\small
\setlength{\tabcolsep}{3pt}
\begin{tabular}{lcccc}
\toprule
\textbf{Type} & \textbf{C0} & \textbf{C\textsubscript{text}} & \textbf{C1} & \textbf{C\textsubscript{dual}} \\
\midrule
inference ($n{=}816$)  & 82.5 & 94.7 & 85.4 & \textbf{95.7} \\
comparison ($n{=}856$) & 66.8 & 48.7 & 46.6 & \textbf{53.6} \\
temporal ($n{=}583$)   & 80.1 & 73.2 & 62.6 & 72.7 \\
\bottomrule
\end{tabular}
\caption{Per-question-type EM (\%) on MultiHop-RAG val ($n{=}2{,}255$, Qwen3.5-27B, hybrid retriever).}
\label{tab:multihop-qtype}
\end{table}

\paragraph{Per-question-type breakdown (Llama-3.1-8B replication).} Under Llama-3.1-8B all three types show positive dual$-$text gains: inference $+$4.4pp (86.2$\rightarrow$90.6), comparison $+$3.7pp (27.7$\rightarrow$31.4), temporal $+$13.4pp (27.4$\rightarrow$40.8). Inference and comparison agree in direction with the Qwen3.5-27B results above; temporal flips from $-$0.5pp (Qwen, CI including zero) to $+$13.4pp, consistent with parametric leakage masking the temporal signal for the stronger memorizer (temporal C0 is 80.1 EM under Qwen3.5-27B). The \emph{direction} of the dual-index gain is thus consistent across both answer models; its magnitude is not (Limitations).

\paragraph{Query-type pattern is externally consistent.}
\citet{han2025graphragsurvey} also report per-query-type accuracy on Llama~3.1-8B (Table~\ref{tab:qtype-extern}). On \emph{comparison} queries the two setups agree: the graph-augmented arm wins in both. Inference and temporal do not transfer across setups---our text arm is far stronger on temporal (72.6 vs.\ 30.70), consistent with generator-strength and leakage differences---so we read this table as external consistency on comparison queries only.

\begin{table}[h]
\centering
\small
\setlength{\tabcolsep}{3pt}
\begin{tabular}{lcccc}
\toprule
\textbf{Type} & \textbf{Han'25} & \textbf{Han'25} & \textbf{Ours} & \textbf{Ours} \\
              & \textbf{RAG}     & \textbf{Graph}   & \textbf{Text} & \textbf{Dual} \\
              & \textbf{(8B)}    & \textbf{(8B)}    & \textbf{(27B)} & \textbf{(27B)} \\
\midrule
Inference  & 92.16 & 86.89 & 93.1 & 94.0 \\
Comparison & 57.59 & 60.63 & 47.3 & 50.1 \\
Temporal   & 30.70 & 50.60 & 72.6 & 72.0 \\
\bottomrule
\end{tabular}
\caption{Per-query-type accuracy (\%): \citet{han2025graphragsurvey} (their setup, Llama-3.1-8B; the ``Graph'' column is their strongest graph arm, Community-GraphRAG Local) vs.\ ours (TF-IDF retriever, EM, Qwen3.5-27B). Their KG-GraphRAG (triplets) arm loses on comparison as well (34.70 vs.\ 57.59). Comparable in direction on comparison queries, not in absolute level.}
\label{tab:qtype-extern}
\end{table}

\section{Cost-matched control detail}
\label{app:isotoken}

\paragraph{Delivery-form replication on MultiHop-RAG.} The three-form comparison of \S\ref{sec:analysis} replicates on MultiHop-RAG ($n{=}2{,}255$, evidence-hit@10, identical hybrid retrieval): text-only 78.2, inline 78.9 ($+$0.76, CI $[+0.27, +1.25]$), unified pool 73.1 at unit level ($-$5.08, CI $[-6.12, -4.01]$) and 77.8 with document collapsing ($-$0.35, CI $[-1.38, +0.71]$), dual \textbf{87.8}---$+$8.9pp over inline (CI $[+8.1, +9.7]$) and $+$10.0pp over the collapsed unified pool (CI $[+9.2, +10.9]$). Unlike on the industrial corpus, inlining is marginally positive (short articles fit the encoder window), but no single-index form approaches the separate index on either corpus.

\paragraph{Sentence-granularity control.} To separate ``LLM-extracted knowledge'' from ``any finer-grained second index,'' we replace the triplet index with a sentence index built from the same 26{,}044 documents: 322{,}320 sentences (rule-based splitting, no LLM), each inheriting its source document's identifiers, retrieved under the identical dual protocol (text top-10 $+$ second-index top-30, hybrid $+$ reranker). On the 762-query gold set: text-only 62.3, sentence-dual \textbf{67.8} ($+$5.51pp, CI $[+3.94, +7.22]$), triplet-dual \textbf{71.4}---the triplet index leads the sentence control by $+$3.54pp (CI $[+1.44, +5.77]$, exact McNemar $p{=}0.0021$, discordant 50/23). The mechanism is consistent with the inlining failure (\S\ref{sec:analysis}): document bodies exceed the dense encoder's input window, so appended triplet text is largely invisible to it and diluted by BM25 length normalization, whereas short standalone units match queries precisely.

Table~\ref{tab:isotoken} reports the per-corpus detail behind the cost-matched control of \S\ref{sec:analysis}: paired dual$-$text deltas under the iso-token match (C\textsubscript{text} given the chunk count whose token budget is nearest C\textsubscript{dual}'s, within $\pm$5\%) and under the document-count match, with 95\% bootstrap CIs (10{,}000 resamples). The industrial corpus reports recall@10 on the 762-query operations-team gold set; the public corpora report evidence-hit@10. MultiHop-RAG and HotpotQA use 500-query subsamples for this control.

\begin{table}[ht]
\centering
\scriptsize
\setlength{\tabcolsep}{2pt}
\begin{tabular}{lrcc}
\toprule
\textbf{Corpus} & $n$ & \textbf{Iso-token $\Delta$ (CI)} & \textbf{Doc-match $\Delta$ (CI)} \\
\midrule
MultiHop-RAG & 500 & $+$9.25 $[+7.63, +10.92]$ & $+$1.85 $[+0.32, +3.42]$ \\
Industrial   & 762 & $+$7.35 $[+5.38, +9.45]$  & $+$3.15 $[+0.79, +5.51]$ \\
WixQA-expert & 200 & $+$4.83 $[+2.42, +7.67]$  & $-$0.08 $[-3.25, +3.00]$ \\
WixQA-simul. & 200 & $+$4.25 $[+1.75, +7.00]$  & $-$2.92 $[-7.17, +1.17]$ \\
HotpotQA     & 500 & $+$1.90 $[+1.00, +2.80]$  & $+$1.40 $[+0.60, +2.20]$ \\
ESCI         & 441 & $-$0.69 $[-1.25, -0.11]$  & $-$0.22 $[-0.56, +0.12]$ \\
\bottomrule
\end{tabular}
\caption{Cost-matched control, paired dual$-$text retrieval deltas (pp) with 95\% CIs in brackets. Iso-token: token-budget-matched text baseline; Doc-match: document-count-matched (which hands the text arm 1.06--2.28$\times$ the token budget).}
\label{tab:isotoken}
\end{table}

\section{Bootstrap CIs and significance tests}
\label{app:bootstrap}

We use percentile bootstrap (1{,}000 resamples, seed 42) to compute 95\% CIs on per-question metrics for MultiHop-RAG ($n{=}2{,}255$) and HotpotQA ($n{=}1{,}500$). The script is included in the supplementary code. Where we additionally report the \emph{share of bootstrap resamples} favoring one configuration, we label it as such: it is a descriptive resampling proportion, not a p-value, and we do not treat it as a hypothesis test (we avoid the symbol $P$ for this share to prevent confusion with a p-value). Significance statements are based on the paired 95\% CI excluding zero.

\subsection*{Hybrid retriever (main experiment; Table~\ref{tab:bootstrap-hybrid})}

\begin{table}[h]
\centering
\small
\setlength{\tabcolsep}{3pt}
\begin{tabular}{lcc}
\toprule
\textbf{Baseline} & \textbf{EM} & \textbf{F1} \\
\midrule
C0                               & 75.9 [74.1, 77.6] & 77.0 [75.2, 78.6] \\
C\textsubscript{text}            & 71.7 [69.9, 73.6] & 72.5 [70.7, 74.4] \\
C1                               & 64.8 [62.9, 66.8] & 65.7 [63.9, 67.7] \\
\textbf{C\textsubscript{dual}}   & \textbf{73.8 [72.1, 75.5]} & \textbf{74.7 [73.0, 76.4]} \\
\bottomrule
\end{tabular}
\caption{Per-baseline 95\% bootstrap CIs on MultiHop-RAG val (\%) under the hybrid retriever (BM25 + BGE-M3 + BGE-reranker-v2-m3).}
\label{tab:bootstrap-hybrid}
\end{table}

\paragraph{Paired bootstrap (EM, hybrid).} C\textsubscript{dual} $-$ C\textsubscript{text} $=$ $+$2.08pp (95\% CI $[+0.98, +3.19]$pp, significant at $\alpha{=}0.05$; 71.71 $\rightarrow$ 73.79). C\textsubscript{dual} $-$ C1 $=$ $+$9.00pp (95\% CI $[+7.45, +10.47]$pp).

\paragraph{Paired bootstrap (official word-intersection Accuracy, hybrid).} Under the identical protocol (percentile bootstrap, 1{,}000 resamples, seed 42) on the per-question official-Accuracy outcomes: C\textsubscript{dual} $-$ C\textsubscript{text} $=$ $+$2.17pp (95\% CI $[+1.06, +3.24]$pp, significant at $\alpha{=}0.05$; 72.82 $\rightarrow$ 74.99). We report Accuracy and EM side by side because the paper's headline MultiHop-RAG deltas (abstract, Tables~\ref{tab:multihop-main} and~\ref{tab:graphrag-detail}) use the official Accuracy, while the EM paragraph above uses Exact Match; the two agree in sign and significance.

\paragraph{Per-question-type paired CIs, hybrid (dual $-$ text, EM).} comparison ($n{=}856$): $+$4.91pp $[+2.80, +7.13]$, significant. inference ($n{=}816$): $+$0.98pp $[-0.12, +2.08]$, narrowly not significant at $\alpha{=}0.05$. temporal ($n{=}583$): $-$0.51pp $[-3.26, +2.06]$, not significant.

\subsection*{TF-IDF retriever (ablation)}

\begin{table}[h]
\centering
\small
\setlength{\tabcolsep}{3pt}
\begin{tabular}{lcc}
\toprule
\textbf{Baseline} & \textbf{EM} & \textbf{F1} \\
\midrule
C0                               & 76.4 [74.5, 78.0] & 77.5 [75.7, 79.1] \\
C\textsubscript{text}            & 70.4 [68.6, 72.3] & 71.2 [69.4, 73.1] \\
C1                               & 60.5 [58.5, 62.4] & 61.2 [59.3, 63.2] \\
\textbf{C\textsubscript{dual}}   & \textbf{71.7 [69.8, 73.5]} & 72.4 [70.6, 74.2] \\
\bottomrule
\end{tabular}
\caption{Per-baseline 95\% bootstrap CIs on MultiHop-RAG val (\%) under the TF-IDF retriever (ablation).}
\label{tab:bootstrap-tfidf-ci}
\end{table}

\paragraph{Paired bootstrap (EM, TF-IDF).} C\textsubscript{dual} $-$ C\textsubscript{text} $=$ $+$1.24pp (95\% CI $[+0.13, +2.31]$pp, significant at $\alpha{=}0.05$).

\subsection*{HotpotQA (hybrid retriever, $k{=}10$)}

Percentile bootstrap (1{,}000 resamples, seed 42) on per-question EM. Overall ($n{=}1{,}500$): C\textsubscript{text} $=$ 58.9\% $[56.5, 61.5]$; C\textsubscript{dual} $=$ 58.3\% $[55.9, 60.7]$; paired dual$-$text $=$ $-$0.67pp $[-1.87, +0.53]$, not significant (CI includes zero; bootstrap share favoring dual $=$ 0.143). By question type: bridge ($n{=}1{,}214$): $-$1.15pp $[-2.64, +0.25]$, not significant; comparison ($n{=}286$): $+$1.40pp $[-1.05, +3.85]$, not significant (bootstrap share favoring dual $=$ 0.852). The positive directional trend in comparison is consistent with the MultiHop-RAG pattern but does not reach significance at this sample size.

\section{ChartQA}
\label{app:chartqa}

This appendix reports a supplementary chart-QA experiment. It is not part of the paper's claims.

\paragraph{Setting.} We test the dual-index pattern when charts are processed offline (e.g., during PDF ingestion) and \textbf{the image is not available at answer time}: the system must answer from a text representation of the chart. C2, the image fed directly to the VLM, is a reference upper bound rather than a competing design; the operative comparison is C0 $\rightarrow$ C\textsubscript{text} $\rightarrow$ C\textsubscript{dual}. Every arm uses Qwen2.5-VL-7B-Instruct with strict relaxed accuracy~\citep{masry2022chartqa}, on ChartQA val ($n{=}1{,}920$ questions) and the held-out test split ($n{=}2{,}500$), under the hybrid retriever of \S\ref{sec:setup} (BM25 + BGE-M3 + BGE-reranker-v2-m3, $k_{\text{text}}{=}10$, $k_{\text{graph}}{=}20$).

\paragraph{Extraction.} Qwen2.5-VL-7B-Instruct reads each chart image twice, from the image alone. One pass writes a one-paragraph caption, and the captions form the text index. The other uses a fixed prompt to emit 5--15 $(S,R,O)$ triplets: chart metadata (type, title, axis labels), one triplet per visible data point (e.g., (\emph{2015}, \emph{value}, \emph{41})), and obvious comparisons such as maxima. These triplets are verbalized and indexed in the second index like the triplets extracted from text. No evaluation question or answer appears in the extraction input, and the prompt's few-shot examples are synthetic. Extraction yields 14{,}232 triplets on val (1{,}051 charts) and 20{,}899 on test (1{,}506 charts).

\paragraph{Correction to an earlier version.} The ChartQA results in an earlier, unpublished version of this paper ($+$5.83pp val, $+$5.56pp test) were affected by a defect in the extraction input: each chart's input also carried up to three of its own evaluation questions with gold answers, and the few-shot examples were taken from val items. Captions were not affected. We removed both, re-extracted the triplets, and re-ran retrieval and answering unchanged; the numbers below replace the earlier ones. Arms without triplets (C0, C\textsubscript{text}, C2) reproduce the earlier values within 0.6pp, so the inflation sat in the triplets. The extraction inputs of the other datasets in this paper contain only document text.

\begin{table}[t]
\centering
\small
\setlength{\tabcolsep}{4pt}
\resizebox{\columnwidth}{!}{%
\begin{tabular}{lcc}
\toprule
 & \textbf{val} ($n{=}1{,}920$) & \textbf{test} ($n{=}2{,}500$) \\
\midrule
C0 (no retrieval) & 14.4 & 13.6 \\
C\textsubscript{text} & 41.4 & 39.7 \\
C1 (triplets only) & 34.8 & 34.8 \\
C\textsubscript{dual} & 44.0 & 41.4 \\
C2 (image $+$ VLM, upper bound) & 85.0 & 87.9 \\
\midrule
Paired dual$-$text (pp) & $+$2.60 & $+$1.64 \\
95\% CI & $[+0.89, +4.43]$ & $[+0.12, +3.24]$ \\
Gained / lost questions & 185 / 135 & 215 / 174 \\
Chart hit (\%): text/graph/dual & 74.2/65.1/79.3 & 70.9/61.0/75.7 \\
\bottomrule
\end{tabular}}
\caption{ChartQA after the correction, strict relaxed accuracy (\%). Chart hit: the gold chart is among the retrieved charts (text top-10, graph top-20, dual is either). Paired percentile bootstrap, 1{,}000 resamples, seed 42.}
\label{tab:chartqa}
\end{table}

\paragraph{Results.} As Table~\ref{tab:chartqa} shows, without the leaked questions C1 falls below C\textsubscript{text} (34.8 vs.\ 41.4 on val, 34.8 vs.\ 39.7 on test), as it does under the TF-IDF retriever on the text corpora, and the dual index adds $+$2.60pp on val and $+$1.64pp on test over text-only retrieval. Both paired CIs exclude zero, but the test lower bound is close to it.

\begin{table}[t]
\centering
\small
\setlength{\tabcolsep}{2pt}
\resizebox{\columnwidth}{!}{%
\begin{tabular}{llccccc}
\toprule
\textbf{Split} & \textbf{Questions} & \textbf{C0} & \textbf{C\textsubscript{text}} & \textbf{C\textsubscript{dual}} & \textbf{$\Delta$ (pp)} & \textbf{95\% CI} \\
\midrule
val & human (960) & 17.2 & 35.8 & 37.3 & $+$1.46 & $[-0.52, +3.65]$ \\
val & augmented (960) & 11.6 & 46.9 & 50.6 & $+$3.75 & $[+0.94, +6.77]$ \\
test & human (1{,}250) & 14.5 & 34.3 & 32.6 & $-$1.76 & $[-3.52, +0.08]$ \\
test & augmented (1{,}250) & 12.8 & 45.1 & 50.2 & $+$5.04 & $[+2.56, +7.44]$ \\
\bottomrule
\end{tabular}}
\caption{ChartQA by question source (strict relaxed accuracy, \%). $\Delta$ is paired dual$-$text. Human questions are written by annotators; augmented questions are template-generated.}
\label{tab:chartqa-source}
\end{table}

\paragraph{Human vs.\ augmented questions.} In Table~\ref{tab:chartqa-source}, on human-written questions the remaining gain is not significant on val and is negative on test, while on template-generated questions it is significant on both splits. The ChartQA gain we can support is therefore concentrated in augmented questions, and we do not claim that the dual index generalizes to charts. The TF-IDF ablation reported in that earlier version used the affected extraction and has not been re-run, so it is removed.

\section{Ablations}
\label{app:ablations}

\paragraph{Asymmetric pool sizes.} We sweep retrieval pool sizes for the industrial corpus ($n{=}200$), holding all other settings fixed. Because triplet documents average 49 tokens vs.\ 2{,}356 for text chunks, asymmetric pools (small text $+$ large graph) trade token budget against coverage. Table~\ref{tab:pool-ablation} reports the main configurations. Two findings: (i) T10$+$G30 matches T30-alone in coverage@10 while using $\approx$1/3 of the text-pool tokens, so the dual index buys coverage cheaper than expanding the text pool; (ii) the most aggressive asymmetry T1$+$G30 matches T10$+$G30's full coverage@1 (47.5) using a single text chunk.

\begin{table}[ht]
\centering
\small
\setlength{\tabcolsep}{4pt}
\begin{tabular}{lccc}
\toprule
\textbf{Config} & \textbf{cov@1} & \textbf{cov@10} & \textbf{Tokens/query} \\
\midrule
T10 (text only)      & 19.5 & 56.0 & $\sim$23K \\
T30 (text only)      & --   & 65.0 & $\sim$71K \\
T15$+$G15            & --   & 67.5 & $\sim$36K \\
\textbf{T10$+$G30}   & \textbf{47.5} & \textbf{64.5} & $\sim$25K \\
T15$+$G30            & --   & 68.0 & $\sim$37K \\
T1$+$G30             & 47.5 & --   & $\sim$3.7K \\
\bottomrule
\end{tabular}
\caption{Asymmetric pool ablation on the industrial corpus ($n{=}200$). Token counts are mean per-query LLM-input tokens. T$x$$+$G$y$ means top-$x$ text + top-$y$ graph triplets unioned and deduplicated.}
\label{tab:pool-ablation}
\end{table}

Triplet-length filter and alias-normalization ablations (orthogonal to the pool-size sweep, do not change the dual$-$text gain by more than $\pm$0.5pp on any dataset) are deferred to the supplementary code repository.

\section{TF-IDF retriever ablation}
\label{app:tfidf}

To verify that the dual-index gain is not an artifact of the strong open-source hybrid retriever (BM25 + BGE-M3 + BGE-reranker-v2-m3) used in the main text, we additionally run a TF-IDF baseline retriever on both public benchmarks. Table~\ref{tab:tfidf-ablation} reports the comparison.

\begin{table}[h]
\centering
\small
\setlength{\tabcolsep}{2pt}
\begin{tabular}{llcc}
\toprule
\textbf{Dataset} & \textbf{Retriever} & \textbf{C\textsubscript{text}} & \textbf{C\textsubscript{dual}} \\
\midrule
MultiHop-RAG (Acc, official) & TF-IDF & 71.26 & 72.59 \\
MultiHop-RAG (Acc, official) & Hybrid & 72.82 & \textbf{74.99} \\
MultiHop-RAG (Evidence Hit) & TF-IDF & 61.8 & \textbf{72.1} \\
MultiHop-RAG (Evidence Hit) & Hybrid & 78.2 & \textbf{87.8} \\
\midrule
HotpotQA (EM, official) & TF-IDF $k{=}5$  & 46.9 & 46.8 \\
HotpotQA (EM, official) & TF-IDF $k{=}10$ & 51.5 & 52.0 \\
HotpotQA (EM, official) & Hybrid $k{=}10$ & 58.9 & 58.3 \\
\bottomrule
\end{tabular}
\caption{TF-IDF vs.\ hybrid retriever ablation on public benchmarks.}
\label{tab:tfidf-ablation}
\end{table}

The dual-over-text gain on MultiHop-RAG grows from $+$1.33pp (TF-IDF) to $+$2.17pp (Hybrid), i.e., the dual-index complementarity is amplified by a stronger underlying retriever. On HotpotQA the answer-side gap remains within $\pm 0.7$pp under both retrievers. Paragraph-level SP \emph{recall} tracks retriever strength (69.8 $\rightarrow$ 82.2 $\rightarrow$ 93.2 for TF-IDF $k{=}5$, TF-IDF $k{=}10$, Hybrid $k{=}10$); SP-F1 (Table~\ref{tab:hotpot}) is not comparable across $k$ because predicting fewer paragraphs inflates precision (39.9 at $k{=}5$).

\section{HotpotQA main results}
\label{app:hotpot-main}

\begin{table}[h]
\centering
\small
\setlength{\tabcolsep}{4pt}
\begin{tabular}{lccccc}
\toprule
 & \multicolumn{2}{c}{\textbf{EM}} & \multicolumn{2}{c}{\textbf{F1}} & \\
\cmidrule(lr){2-3}\cmidrule(lr){4-5}
\textbf{Retriever} & C\textsubscript{text} & C\textsubscript{dual} & C\textsubscript{text} & C\textsubscript{dual} & \textbf{SP-F1} \\
\midrule
TF-IDF $k{=}5$  & 46.9 & 46.8 & 59.0 & 59.0 & 39.9 \\
TF-IDF $k{=}10$ & 51.5 & \textbf{52.0} & 64.9 & 65.1 & 27.4 \\
\textbf{Hybrid $k{=}10$} & \textbf{58.9} & 58.3 & \textbf{73.6} & 73.5 & 31.1 \\
\bottomrule
\end{tabular}
\caption{HotpotQA dev (distractor, 1{,}500 questions; answers generated with Qwen3.5-27B-FP8). Answer EM/F1 follow Yang et al.\ official scoring~\citep{yang2018hotpotqa}. SP-F1 is reported at paragraph granularity (the granularity at which our system retrieves) and is not comparable across $k$, since predicting fewer paragraphs inflates precision; sentence-level approximation is in Appendix~\ref{app:hotpot-sentence-sp}.}
\label{tab:hotpot}
\end{table}

\section{HotpotQA sentence-level SP-F1 (approximation)}
\label{app:hotpot-sentence-sp}

Our system retrieves at paragraph granularity; consequently the official Yang et al.\ sentence-level SP-F1 is not directly applicable. As a lower-bound approximation, we treat every sentence of a retrieved paragraph as a positive SP prediction and score against the gold $(title, sent\_id)$ pairs. Under the hybrid retriever this approximation yields SP-F1$_\text{sent}$ $= 23.27\%$ with precision $14.68\%$ and recall $93.34\%$---the low precision reflects that we predict every sentence of every retrieved paragraph rather than running a sentence-evidence selector. We report this number for completeness, but caution against direct comparison with leaderboard submissions that explicitly model sentence-level evidence selection, which is orthogonal to our retrieval architecture contribution.

\end{document}